%% file: CameraReady2027.tex
\documentclass[letterpaper]{article}
\usepackage[preprint]{aaai2027}
\usepackage[hyphens]{url}
\usepackage{graphicx}
\usepackage{natbib}
\usepackage{caption}
\usepackage{amsmath,amssymb,amsthm}
\usepackage{algorithm}
\usepackage{algorithmic}
\usepackage{booktabs}
\usepackage{array}
\usepackage{microtype}
\DeclareMathOperator*{\argmax}{arg\,max}
\DeclareMathOperator{\argmin}{argmin}

\newtheorem{proposition}{Proposition}[section]

\title{Confidence-Guided Candidate Elimination and Cross-Stage Dense Routing for Convolutional Differentiable Logic Networks}
\author{
    Pei Pan\textsuperscript{\rm 1},
    Jianhang Zhou\textsuperscript{\rm 2},
    Xiupeng Shi\textsuperscript{\rm 1},
    Wang Kang\textsuperscript{\rm 3},
    Yanan Liu\textsuperscript{\rm 1,4}\corresponding
}
\affiliations{
    \textsuperscript{\rm 1}School of Microelectronics, Shanghai University, Shanghai, China\\
    \textsuperscript{\rm 2}School of Computer Engineering and Science, Shanghai University, Shanghai, China\\
    \textsuperscript{\rm 3}School of Integrated Circuits Science and Engineering, Beihang University, Beijing, China\\
    \textsuperscript{\rm 4}Shanghai Key Laboratory of Chips and Systems for Intelligent Connected
Vehicle, Shanghai, China\\
    panpei@shu.edu.cn, richzhou@shu.edu.cn, sxp@shu.edu.cn\\
    wkang@buaa.edu.cn, yanan\_liu@shu.edu.cn
}

\begin{document}
\maketitle
\pagestyle{plain}
\raggedbottom
\thispagestyle{plain}

\begin{abstract}
Differentiable logic gate networks (DLGNs) directly learn Boolean circuits,
making them attractive for resource-constrained edge inference. However, the
residual initialization used to train deep convolutional DLGNs can strongly
dominate the resulting architecture. We observe that $82.67\%$ of the
discretized gates remain the initialized identity operation after training,
revealing insufficient architectural adaptation. To address
this issue, we propose \textbf{CLEAR}
(\textbf{C}onfidence-guided \textbf{L}ogic candidate
\textbf{E}limination \textbf{A}nd \textbf{R}etraining), together with
\textbf{CSDLR} (\textbf{C}ross-\textbf{S}tage
\textbf{D}ense \textbf{L}ogic \textbf{R}outing). CLEAR improves the
exploration and competition of Boolean candidates, while CSDLR enhances
information and gradient propagation across logic stages. These two stages respectively improve gradient
propagation and gate exploration, and can be jointly incorporated into
convolutional DLGNs. Experimental analysis shows that the proposed framework reduces the
proportion of identity gates to $28.49\%$, resulting in a less
initialization-dominated gate distribution. On CIFAR-10, the small and large models achieve
$78.13\%$ accuracy with $3.14$M gates and $87.61\%$ accuracy with $60.34$M
gates, respectively. At a comparable gate budget, the large model surpasses
LogicTreeNet-G by $1.32$\%. On CIFAR-100, the proposed
framework improves accuracy from $39.53\%$ to $50.05\%$ at the same
$11.84$M deployed-gate count. These results demonstrate that CLEAR and CSDLR
effectively alleviate initialization dominance and improve the
accuracy--gate-count trade-off while retaining efficient, deterministic
Boolean-circuit inference.
\end{abstract}

\begin{links}
\link{Code}
{https://github.com/campione507/CLEAR-CSDLR}
\end{links}

\section{Introduction}
\label{sec:introduction}
The increasing computational and energy demands of deep neural networks have
made efficient inference on resource-constrained devices an important research
objective~\cite{wang2025autoodl,liu2023insensor,liu2020high}. Quantized and
binary networks reduce arithmetic precision~\cite{hirtzlin2020digital}, while
lookup-table and weightless models replace multiply--accumulate operations with simpler hardware
primitives~\cite{umuroglu2020logicnets,bacellar2024differentiable,
benamira2024truth,andronic2025neuralutassemble}. Differentiable logic gate
networks (DLGNs) take a more direct approach to hardware-native learning:
each two-input unit is optimized as a continuous mixture over the 16 binary
Boolean functions and discretized to a single function for inference
~\cite{petersen2022deep}. The resulting network can be exported as a
deterministic Boolean circuit executed entirely through bitwise logic.

\begin{figure}[t!]
    \centering
    \includegraphics[width=0.98\columnwidth]{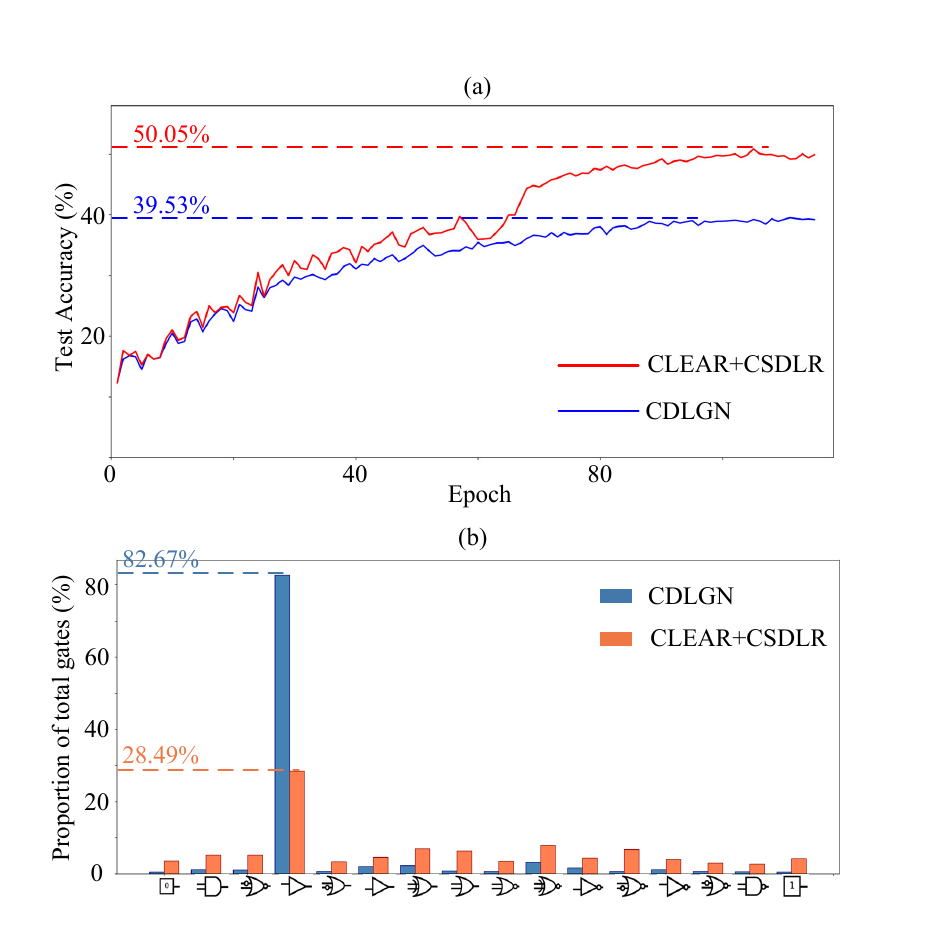}
    \caption{Comparison of CDLGN and CLEAR+CSDLR on CIFAR-100.
(a) Test accuracy over training epochs.
(b) Distribution of discretized Boolean gates after training.
CLEAR+CSDLR achieves higher accuracy and a substantially more diverse gate distribution than the baseline CDLGN.}
    \label{fig:motivation}
\end{figure}

Convolutional DLGNs extend this paradigm to image recognition using
logic-tree convolutions, logical pooling, and deep stacks of logic units
~\cite{petersen2024convolutional}. Training these networks, however, relies
strongly on the residual initialization introduced by
Petersen et al.~\cite{petersen2024convolutional}. A pass-through function is assigned an
initial logit of $5$, while the other 15 functions are initialized to zero,
placing approximately $90.8\%$ of the initial probability mass on a single
identity-like operation. Although this initialization facilitates loss
backpropagation through deep logic networks, it also creates highly asymmetric gate competition:
low-probability functions contribute little to the relaxed output and receive
weak updates. Consequently, an optimization mechanism introduced to stabilize
training may persist as a strong architectural prior after discretization. We observe this initialization dominance directly. As shown in
Fig.~\ref{fig:motivation}, $82.67\%$ of the gates in a controlled
CIFAR-100 sequential model remain the initialized identity operation after
training. This concentration coincides with limited adaptation of the
discretized architecture and a test accuracy of only $39.53\%$. The phenomenon
is related to the preference for easily optimized skip operations in
differentiable architecture search~\cite{chu2020fair}, where an operation
with an early optimization advantage can dominate continuous competition.
Existing DLGN studies improve gate relaxation, gradient estimation,
parameterization, or input connectivity
~\cite{yousefi2025mind,ruttgers2025light,
kim2026cage,mommen2026fully}, but do not jointly address identity-biased gate
competition and the long information paths encountered by early logic layers.

To address above-mentioned limitations, we introduce two complementary mechanisms.
\textbf{CSDLR}
(\textbf{C}ross- \textbf{S}tage
\textbf{D}ense \textbf{L}ogic \textbf{R}outing)
 aligns and reuses
intermediate logic features across network stages and in the final classifier,
providing shorter paths from shallow representations to the task objective.
In parallel, \textbf{CLEAR}
(\textbf{C}onfidence-guided \textbf{L}ogic candidate
\textbf{E}limination \textbf{A}nd \textbf{R}etraining)
progressively removes persistently uncompetitive Boolean candidates and
retrains the resulting compact candidate spaces before discretization.
CSDLR improves feature and gradient propagation across network depth, whereas
CLEAR strengthens competition among Boolean functions within each logic unit.
Their combination therefore addresses initialization dominance at both the
network-topology and gate-search levels while preserving deterministic,
logic-only inference. Our main contributions are summarized as follows:
\begin{itemize}
\item We quantitatively characterize the persistent architectural bias
induced by residual initialization in convolutional DLGNs. In a controlled
CIFAR-100 model, $82.67\%$ of the discretized neurons retain the
initialized identity function, demonstrating that an optimization strategy
intended to facilitate backpropagation can substantially determine the
final Boolean architecture.

\item We introduce two complementary mechanisms operating at different
levels of the network: \textbf{CSDLR} improves cross-stage feature and
gradient propagation, while \textbf{CLEAR} progressively identifies a
compact four-candidate subspace and retrains it without the original
initialization bias. Controlled ablations show that CSDLR and CLEAR
individually improve CIFAR-100 accuracy by $3.94$ and $5.81$ percentage
points, respectively. CLEAR additionally reduces the identity-gate ratio
from $82.67\%$ to $26.78\%$, a decrease of $55.89$ percentage points.

\item We demonstrate improved accuracy--resource--latency trade-offs after
hard discretization. On CIFAR-100, CSDLR+CLEAR increases accuracy from
$39.53\%$ to $50.05\%$ at the same $11.84$M deployed-gate count, yielding
a $10.52$-percentage-point improvement while reducing the identity-gate
ratio to $28.49\%$. On CIFAR-10, the large model achieves $87.61\%$
accuracy with $60.34$M gates, outperforming LogicTreeNet-G by $1.32$
percentage points while using $0.66$M fewer gates. The small and large
circuits retain deterministic logic-only inference with latencies of
$9$\,ns and $112$\,ns, respectively; the small-model FPGA measurement
further agrees with the Vivado timing result.

\end{itemize}

\section{Related Work}
\label{sec:related_work}

\paragraph{Differentiable logic networks.}
Differentiable logic gate networks learn hardware-executable circuits by
relaxing two-input Boolean gates during training and discretizing them for
inference~\cite{petersen2022deep}. LogicTreeNet extends this framework to image
classification with logic-tree convolutions, pooling, and residual
initialization~\cite{petersen2024convolutional}. Subsequent studies improve
gate optimization through stochastic selection~\cite{kim2023deep,yousefi2025mind}
and confidence-adaptive gradients~\cite{kim2026cage}. Light DLGNs
reparameterize logic neurons to reduce redundancy and improve gradient
flow~\cite{ruttgers2025light}, while WARP uses a Walsh-basis representation and
stochastic smoothing~\cite{gerlach2026warp}.

Connectivity and circuit complexity provide further directions. LILogicNet
learns sparse gate interconnections~\cite{fojcik2026lilogicnet}, while fully
trainable DLGNs jointly optimize gate functions and
connections~\cite{mommen2026fully}. Compact Boolean Networks combine
connection learning with adaptive discretization~\cite{wang2026compact}; unit
tying simplifies trained circuits by fixing selected outputs to
constants~\cite{lee2026unittying}. Related lookup-table work includes
differentiable weightless networks~\cite{bacellar2024differentiable} and the
BitLogic design-space framework~\cite{buehrer2026bitlogic}, while scalability
studies examine output aggregation and temperature
selection~\cite{braendle2025scalability}.

\paragraph{Architecture search and dense connectivity.}
DARTS relaxes discrete operation choices for gradient-based architecture
search~\cite{liu2019darts}. FairDARTS analyzes competition bias towards skip
connections~\cite{chu2020fair}, whereas ASAP combines annealing with
progressive operation pruning~\cite{noy2020asap}. Residual and densely
connected networks provide complementary ways to propagate information and
reuse features across layers~\cite{he2016deep,huang2017densely}.

Prior studies have improved gate optimization and connectivity, yet residual
initialization can bias Boolean-function competition toward identity, while
sequential architectures limit direct reuse of intermediate features across
stages. To address these complementary challenges, CLEAR refines each neuron's
candidate set and retrains the network, whereas CSDLR routes aligned features
across stages.

\section{Method}
\label{sec:method}
\begin{figure*}[!t]
    \centering
    \includegraphics[width=\textwidth]{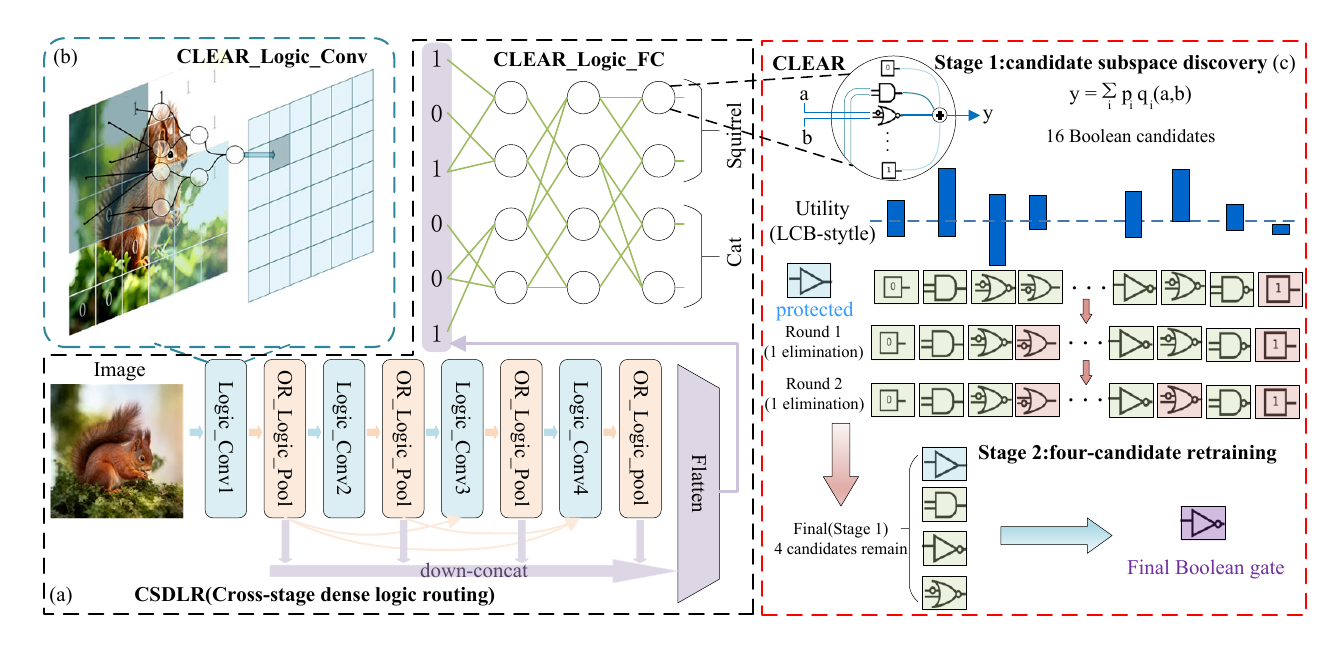}
    \caption{Overview of the proposed framework.
    (a) The overall convolutional logic network with Cross-Stage Dense Logic
    Routing (CSDLR), which aligns and reuses intermediate representations in
    subsequent stages and the logic fully connected classifier.
    (b) The convolutional connectivity of two-input probabilistic logic neurons,
    where local features are recursively combined into logic representations.
    (c) CLEAR within each logic neuron. Stage 1 protects the initialized identity
    function and progressively eliminates persistently uncompetitive
    non-identity candidates until four candidates remain. Stage 2 fixes and
    reinitializes the reduced candidate set, retrains the network, and selects one
    final Boolean function per neuron.}
    \label{fig:overview}
\end{figure*}
\subsection{Overview}
\label{sec:method_overview}

Convolutional and fully connected logic layers use the same two-input
probabilistic neuron and differ only in connectivity. Residual initialization
helps propagate signals through deep networks but creates asymmetric Boolean
candidate competition. We address the resulting problem at two levels:
CSDLR shortens network-level information paths
(Fig.~\ref{fig:overview}(a)), and CLEAR discovers and retrains a compact
candidate subspace within every convolutional and fully connected logic neuron
(Fig.~\ref{fig:overview}(c)).

\subsection{Cross-Stage Dense Logic Routing}
\label{sec:csdlr}

Conventional convolutional logic networks propagate shallow features through
a sequential stack of logic convolution and pooling blocks. Consequently,
early representations reach the classification objective through long chains
of logic transformations. CSDLR introduces cross-stage routes that reuse
intermediate representations in later stages and in the final classifier. Let $\mathbf{h}_l$ denote the output of logic block $l$, and let
$\mathcal{P}_l$ contain the preceding blocks connected to it. Features from
different stages are first aligned in spatial resolution and then
concatenated:
\begin{equation}
\overline{\mathbf{h}}_l
=
\operatorname{Concat}_{j\in\mathcal{P}_l}
\mathcal{D}_{j\rightarrow l}(\mathbf{h}_j),
\qquad
\mathbf{h}_l
=
\Phi_l(\overline{\mathbf{h}}_l),
\label{eq:dense_logic_paths}
\end{equation}
where $\mathcal{D}_{j\rightarrow l}$ is a resolution-alignment operator and
$\Phi_l$ is a block composed of two-input logic neurons. Multi-level aligned
features are similarly concatenated before the logic fully connected
classifier. CSDLR changes only feature routing between logic blocks. It does not modify
the formulation of an individual logic neuron or introduce non-Boolean
operations into the discretized network.

\subsection{CLEAR Candidate Subspace Discovery}
\label{sec:clear_discovery}

CLEAR operates independently inside every probabilistic logic neuron,
regardless of whether the neuron belongs to a convolutional or fully
connected layer.

\paragraph{Logic candidate representation.}
A two-input Boolean function defines four binary outputs and therefore has
$2^4=16$ possible forms. We denote the complete library by
\begin{equation}
\mathcal{G}=\{g_1,g_2,\ldots,g_{16}\}.
\end{equation}
For neuron $n$, let $\mathcal{A}_n\subseteq\mathcal{G}$ be its active
candidate set and $z_{n,i}$ the logit of candidate $g_i$. Given two selected
inputs $a_{n,o}$ and $b_{n,o}$, its candidate probabilities and relaxed
output are
\begin{align}
p_{n,i}
&=
\frac{\exp(z_{n,i}/\tau)}
{\sum_{j\in\mathcal{A}_n}\exp(z_{n,j}/\tau)},                                      \\
y_{n,o}
&=
\sum_{i\in\mathcal{A}_n}
p_{n,i}g_i(a_{n,o},b_{n,o}),
\label{eq:logic_neuron}
\end{align}
where $\tau$ is the Softmax temperature and $o$ indexes samples or spatial
positions. Let $g_{\mathrm{id}}$ denote the identity function used for residual
initialization. If its initial logit is $c$ and all other logits are zero,
its initial probability is
\begin{equation}
p_{\mathrm{id}}^{(0)}
=
\frac{\exp(c/\tau)}
{\exp(c/\tau)+15}.
\label{eq:identity_probability}
\end{equation}
A large $c$ preserves signals but gives the identity candidate a substantial
advantage before task-dependent competition begins.

\paragraph{Probability-debiased utility.}
Ranking candidates directly by probability or logit would inherit this
initialization bias. CLEAR instead estimates the local task utility of each
candidate. Let
$q_{n,o}=\partial\mathcal{L}_{\mathrm{task}}/\partial y_{n,o}$.
Using a first-order approximation, we define
\begin{equation}
r_{n,i}
=
-\frac{1}{|\Omega_n|}
\sum_{o\in\Omega_n}
q_{n,o}
\left[g_i(a_{n,o},b_{n,o})-y_{n,o}\right],
\label{eq:candidate_utility}
\end{equation}
where $\Omega_n$ contains the observations associated with neuron $n$.
A positive $r_{n,i}$ indicates that replacing the mixture with $g_i$ is
locally predicted to decrease the task loss.

The corresponding architecture gradient satisfies
\begin{equation}
\frac{\partial\mathcal{L}_{\mathrm{task}}}
{\partial z_{n,i}}
=
-\frac{|\Omega_n|}{\tau}p_{n,i}r_{n,i}.
\label{eq:utility_gradient_relation}
\end{equation}
Thus, the ordinary logit gradient is directly scaled by $p_{n,i}$, which can
suppress useful low-probability functions. CLEAR uses $r_{n,i}$ as
probability-debiased competition evidence. The derivation of
Eq.~\eqref{eq:utility_gradient_relation} is provided in the appendix.

\paragraph{Stable competition score.}
Minibatch utilities are noisy and may have different scales across neurons.
CLEAR therefore normalizes and clips each utility using a running second
moment, producing $\widetilde r_{n,i}$. For every active non-identity
candidate, it maintains fast and slow exponential moving averages
$\mu_{n,i}^{f}$ and $\mu_{n,i}^{s}$, together with a moving variance
$v_{n,i}$.

The uncertainty radius and conservative comparison interval are
\begin{align}
B_{n,i}
&=
\kappa\sqrt{v_{n,i}+\epsilon}
+
\gamma\left|\mu_{n,i}^{f}-\mu_{n,i}^{s}\right|,                                  \\
L_{n,i}
&=
\mu_{n,i}^{f}-B_{n,i},
\qquad
U_{n,i}
=
\mu_{n,i}^{f}+B_{n,i}.
\label{eq:comparison_interval}
\end{align}
The variance term measures stochastic uncertainty, while the fast--slow
difference measures temporal drift. Unstable candidates consequently receive
wider intervals and require stronger evidence before elimination.

\paragraph{One-by-one candidate elimination.}
During Stage 1, the initialized identity function is protected. CLEAR
therefore competes only over
\begin{equation}
\mathcal{C}_n
=
\mathcal{A}_n\setminus\{g_{\mathrm{id}}\}.
\end{equation}
Because the final subspace contains one identity and three non-identity
functions, the third-ranked non-identity candidate according to $L_{n,i}$
defines the retention boundary. Denote this candidate by $b_n$. A lower-ranked candidate $g_j$ fails an elimination check when
\begin{equation}
U_{n,j}<L_{n,b_n}-m,
\label{eq:elimination_condition}
\end{equation}
where $m\geq0$ is a safety margin. Each candidate maintains a consecutive
failure counter:
\begin{equation}
c_{n,j}
\leftarrow
\begin{cases}
c_{n,j}+1, & U_{n,j}<L_{n,b_n}-m,\\
0,         & \text{otherwise}.
\end{cases}
\label{eq:patience_counter}
\end{equation}
A candidate becomes removable only after $P$ consecutive failures. If
multiple candidates satisfy this condition, CLEAR eliminates only the one
with the smallest upper score:
\begin{equation}
j^\star
=
\argmin_{j:\,c_{n,j}\geq P}U_{n,j},
\qquad
\mathcal{A}_n
\leftarrow
\mathcal{A}_n\setminus\{g_{j^\star}\}.
\label{eq:removed_candidate}
\end{equation}
At each confidence-guided check, a neuron removes at most one non-identity
candidate. The process reduces the active set from 16 to four, retaining the
protected identity and three selected non-identity functions.

\subsection{Four-Candidate Retraining and Discretization}
\label{sec:four_candidate_retraining}

Let $\mathcal{A}_n^\star$ denote the four-candidate set discovered for neuron
$n$. The Stage-I logits contain the effects of residual initialization,
unequal survival durations, and repeated probability renormalization.
Continuing directly from these logits could therefore preserve the numerical
advantages accumulated during candidate discovery.

As illustrated in the lower part of Fig.~\ref{fig:overview}(c), Stage 2
freezes the candidate sets and reinitializes the surviving logits:
\begin{equation}
z_{n,i}\sim\mathcal{N}(0,\sigma^2),
\qquad i\in\mathcal{A}_n^\star,
\label{eq:logit_reinitialization}
\end{equation}
where a small $\sigma$ gives the four candidates approximately equal initial
probabilities. Their optimizer states are reset simultaneously. The complete network, including CSDLR and all convolutional and fully
connected logic neurons, is then retrained using only the original task loss.
Candidate elimination and utility statistics are disabled. After retraining,
the final function of neuron $n$ is
\begin{equation}
\widehat i_n
=
\argmax_{i\in\mathcal{A}_n^\star}z_{n,i},
\qquad
\widehat y_{n,o}
=
g_{\widehat i_n}(a_{n,o},b_{n,o}).
\label{eq:discretization}
\end{equation}
All probabilities and competition statistics are removed after training,
leaving one deterministic Boolean function per logic neuron.

\begin{algorithm}[t]
\caption{CLEAR Candidate Discovery and Retraining}
\label{alg:clear_training}
\small
\begin{algorithmic}[1]
\REQUIRE Boolean library $\mathcal{G}$; protected identity
$g_{\mathrm{id}}$; warm-up $T_{\mathrm{w}}$; check interval $\Delta$;
patience $P$; margin $m$
\ENSURE One Boolean function $\widehat i_n$ for every logic neuron

\STATE Initialize $\mathcal{A}_n\leftarrow\mathcal{G}$ and apply residual
initialization to every neuron

\STATE \textbf{Stage 1: candidate subspace discovery}
\WHILE{$\max_n|\mathcal{A}_n|>4$}
    \STATE Optimize the CSDLR network using $\mathcal{L}_{\mathrm{task}}$
    \STATE Compute candidate utilities and update comparison intervals
    \IF{$t\geq T_{\mathrm{w}}$ and $t\bmod\Delta=0$}
        \FOR{each neuron $n$ with $|\mathcal{A}_n|>4$}
            \STATE Rank non-identity candidates by $L_{n,i}$
            \STATE Update failure counters using
            Eq.~\eqref{eq:patience_counter}
            \IF{one or more candidates have $c_{n,j}\geq P$}
                \STATE Remove the candidate with the smallest $U_{n,j}$
            \ENDIF
        \ENDFOR
    \ENDIF
\ENDWHILE

\STATE \textbf{Stage 2: four-candidate retraining}
\STATE Freeze candidate sets and reinitialize surviving logits
\STATE Reset optimizer states and disable candidate elimination
\STATE Retrain the complete network using $\mathcal{L}_{\mathrm{task}}$
\STATE Select $\widehat i_n=
\argmax_{i\in\mathcal{A}_n^\star}z_{n,i}$ for every neuron
\RETURN $\{\widehat i_n\}$
\end{algorithmic}
\end{algorithm}

\paragraph{Deployment complexity.}
For $N$ logic neurons, Stage 1 starts with $16N$ candidate logits, whereas
Stage 2 optimizes $4N$ logits. The utility and uncertainty statistics are
used only during candidate discovery and are discarded afterward. At
deployment, each neuron retains one Boolean function, so CLEAR introduces no
additional probabilistic or floating-point computation into the exported
logic circuit.
\section{Experiments}
\label{sec:experiments}

We evaluate CSDLR and CLEAR in terms of classification accuracy, deployed
Boolean-gate count, component effectiveness, learned gate distributions, and
Vivado-simulated inference latency.

\subsection{Experimental Setup}
\label{sec:experimental_setup}

Experiments are conducted on CIFAR-10 and CIFAR-100
\cite{krizhevsky2009learning}, each containing 50,000 training and 10,000 test
images of size $32\times32$. We report top-1 accuracy after hard
discretization, deployed Boolean-gate count, the identity-gate ratio
$R_{\mathrm{id}}$, its layer-wise distribution, and end-to-end latency from
Vivado simulation.

\paragraph{Models and configurations.}
All variants use the two-input probabilistic logic neurons, logic-tree
convolutions, logical pooling, and logic classifiers of CDLGN
\cite{petersen2024convolutional}; convolutional and fully connected layers use
the same Boolean-neuron formulation and differ only in connectivity. CDLGN
denotes the original sequential topology with all 16 Boolean candidates,
CSDLR changes only the inter-stage routing, CDLGN+CLEAR applies candidate
elimination to the original topology, and CSDLR+CLEAR combines both
components.

On CIFAR-10, CSDLR+CLEAR-S and CSDLR+CLEAR-L use nominal convolutional scales
corresponding to LogicTreeNet-M and LogicTreeNet-G, respectively. The reported deployed gate counts are approximately matched to those of
LogicTreeNet-M and LogicTreeNet-G, respectively. On CIFAR-100, all controlled
variants use $k=1024$, identical convolutional widths and depths, and
five-times-wider fully connected logic layers to accommodate 100 classes.
They share the same optimizer and training budget; only
the routing topology and/or candidate optimization differ.

\paragraph{Optimization.}
All models trained in this work use AdamW with cosine learning-rate decay.
CSDLR+CLEAR-S and CSDLR+CLEAR-L are trained for 80K and 120K steps,
respectively, while all CIFAR-100 variants use 120K steps.
CLEAR first discovers a four-candidate subspace, then reinitializes and
retrains the surviving candidates using the original classification objective.
Detailed optimization settings and additional experiments are provided in
the supplementary material.

\paragraph{Hardware implementation.}
After discretization, each logic neuron is converted into a deterministic two-input Boolean function, allowing the entire network to be implemented as a purely combinational logic circuit. We deploy the small model on a Xilinx AX7010 FPGA board and directly measure its inference latency. The measured latency closely matches the post-implementation timing simulation in Vivado, validating the reliability of the simulation-based evaluation. Due to its larger circuit scale, the latency of the large model is evaluated using Vivado implementation and timing simulation.
Hardware implementation and measurement details are provided in the supplementary material.

\subsection{Main Classification Results}
\label{sec:main_results}

Table~\ref{tab:acc_gates} compares the proposed complete models with
representative hardware-oriented networks and convolutional logic networks in
terms of test accuracy and deployed Boolean-gate count.

\begin{table}[t]
\centering
\setlength{\tabcolsep}{3pt}
{\small
\begin{tabular*}{\columnwidth}
{@{\extracolsep{\fill}}p{0.62\columnwidth}rr@{}}
\toprule
\textbf{Method} & \textbf{Acc. (\%)} & \textbf{Gates} \\
\midrule
\multicolumn{3}{c}{\textbf{CIFAR-10}} \\
\midrule
TTNet-S~\cite{benamira2024truth}
    & 50.10 & 0.57M \\
TTNet-L~\cite{benamira2024truth}
    & 70.75 & 189M \\
FINN CNV~\cite{umuroglu2017finn}
    & 80.10 & 901M \\
LUTNet~\cite{wang2019lutnet}
    & 84.95 & 1\,290M \\
RebNet (1 res.)~\cite{ghasemzadeh2023rebnet}
    & 80.59 & 2\,270M \\
RebNet (2 res.)~\cite{ghasemzadeh2023rebnet}
    & 85.94 & 2\,830M \\
XNOR-Net~\cite{rastegari2016xnor}
    & 86.28 & 1\,780M \\
BinaryNet~\cite{courbariaux2016binarynet}
    & 88.60 & 4\,090M \\
Zhao FPGA-BNN~\cite{zhao2017bnnfpga}
    & 88.54 & 4\,940M \\
FBNA CNV~\cite{fbna2018}
    & 88.61 & 5\,540M \\
Hirtzlin BNN~\cite{petersen2024convolutional}
    & 91.00 & 87\,400M \\
\midrule
LogicTreeNet-M~\cite{petersen2024convolutional}
    & 71.01 & 3.08M \\
LogicTreeNet-B~\cite{petersen2024convolutional}
    & 80.17 & 16.00M \\
LogicTreeNet-L~\cite{petersen2024convolutional}
    & 84.99 & 28.90M \\
LogicTreeNet-G~\cite{petersen2024convolutional}
    & 86.29 & 61.00M \\
\textbf{CSDLR+CLEAR-S (Ours)}
    & \textbf{78.13} & \textbf{3.14M} \\
\textbf{CSDLR+CLEAR-L (Ours)}
    & \textbf{87.61} & \textbf{60.34M} \\
\midrule
\multicolumn{3}{c}{\textbf{CIFAR-100}} \\
\midrule
CDLGN
    & 39.53 & 11.84M \\
\textbf{CSDLR+CLEAR (Ours)}
    & \textbf{50.05} & \textbf{11.84M} \\
\bottomrule
\end{tabular*}}
\caption{Top-1 accuracy and deployed Boolean-gate count on CIFAR-10 and
CIFAR-100. The CIFAR-10 models use nominal scales corresponding to
LogicTreeNet-M and LogicTreeNet-G. Their reported gate counts are approximately
matched to those of CSDLR+CLEAR-S and CSDLR+CLEAR-L, respectively. The CIFAR-100
CDLGN and CSDLR+CLEAR models use the same $k=1024$ configuration,
convolutional dimensions, five-times-wider fully connected layers, and
reported gate count. Published CIFAR-10 accuracy and gate counts are from
\citet{petersen2024convolutional}. M denotes millions of Boolean gates.}
\label{tab:acc_gates}
\end{table}

\paragraph{Results on CIFAR-10.}
At the small nominal scale, CSDLR+CLEAR-S achieves $78.13\%$ accuracy with
$3.14$M Boolean gates, outperforming LogicTreeNet-M by $7.12$ percentage
points. LogicTreeNet-M contains $3.08$M gates, compared with $3.14$M for
CSDLR+CLEAR-S, a difference of approximately $1.95\%$.

At the large scale, CSDLR+CLEAR-L obtains $87.61\%$ accuracy with $60.34$M
gates. LogicTreeNet-G obtains $86.29\%$ accuracy with $61.00$M gates.
The complete model consequently improves accuracy by $1.32$ percentage points
while using $0.66$M fewer reported gates. This comparison demonstrates an improved accuracy--gate-count operating point at
the largest CIFAR-10 scale.

\paragraph{Results on CIFAR-100.}
The original CDLGN obtains $39.53\%$ accuracy with $11.84$M deployed Boolean
gates. Under the same reported gate count, CSDLR+CLEAR achieves $50.05\%$,
corresponding to an absolute improvement of $10.52$ percentage points.

This result evaluates the complete model and should not be attributed to
CLEAR alone. CDLGN and CSDLR+CLEAR differ in both inter-stage routing and
candidate-space optimization. We therefore conduct component-wise ablations
to separately quantify the contributions of CSDLR and CLEAR.

\subsection{Ablation Study}
\label{sec:ablation}

Table~\ref{tab:component_ablation} presents controlled ablations on
CIFAR-100. All four variants use $k=1024$, identical convolutional-stage
widths and depths, identical five-times-wider fully connected logic layers,
and the same optimizer, augmentation, and total training budget.

\begin{table}[t]
\centering
\setlength{\tabcolsep}{4pt}

{\small
\begin{tabular}{@{}lcccc@{}}
\toprule
\textbf{Variant} &
\textbf{CSDLR} &
\textbf{CLEAR} &
\shortstack{\textbf{Acc.}\\\textbf{(\%)}} &
\shortstack{\textbf{$R_{\mathrm{id}}$}\\\textbf{(\%)}} \\
\midrule
CDLGN
    & $\times$ & $\times$ & 39.53 & 82.67 \\
CSDLR
    & $\checkmark$ & $\times$ & 43.47 & 83.62 \\
CDLGN+CLEAR
    & $\times$ & $\checkmark$ & 45.34 & 26.78 \\
CSDLR+CLEAR
    & $\checkmark$ & $\checkmark$ & \textbf{50.05} & 28.49 \\
\bottomrule
\end{tabular}}
\caption{Component-wise ablation on CIFAR-100. CDLGN uses the original
sequential topology and retains all 16 Boolean candidates. CSDLR changes only
the inter-stage routing topology. CDLGN+CLEAR retains the original topology
and applies candidate elimination and four-candidate retraining.
CSDLR+CLEAR combines both components. $R_{\mathrm{id}}$ denotes the
proportion of identity gates after hard discretization.}
\label{tab:component_ablation}
\end{table}

\paragraph{Effect of CSDLR.}
Replacing the original sequential routing of CDLGN with CSDLR, while retaining
all 16 Boolean candidates, improves accuracy from $39.53\%$ to $43.47\%$.
This corresponds to a gain of $3.94$ percentage points. The identity-gate ratio changes only from $82.67\%$ to $83.62\%$.
Therefore, CSDLR alone improves classification accuracy without alleviating
identity-dominated gate selection. This result agrees with the intended role
of CSDLR: it improves cross-stage feature reuse and provides shorter
information paths, but does not directly modify competition among Boolean
candidates.

\paragraph{Effect of CLEAR.}
Applying CLEAR to the original CDLGN topology improves accuracy from
$39.53\%$ to $45.34\%$, corresponding to a gain of $5.81$ percentage points.
More importantly, the identity-gate ratio decreases from $82.67\%$ to
$26.78\%$. Because CDLGN and CDLGN+CLEAR have the same sequential topology, the change in
gate distribution is attributable to candidate elimination and four-candidate
retraining rather than to dense routing. This comparison directly validates
CLEAR as a candidate-space refinement method.

\paragraph{Complementarity of CSDLR and CLEAR.}
The complete CSDLR+CLEAR model achieves the highest accuracy of $50.05\%$.
It exceeds CSDLR by $6.58$ percentage points and CDLGN+CLEAR by $4.71$
percentage points.

The results show that the two methods address different limitations.
CSDLR improves information propagation at the network-topology level, whereas
CLEAR reduces residual-initialization dominance within individual logic
neurons. Their combination yields a larger accuracy gain than either
component alone.

\paragraph{Component and stage ablations on CIFAR-10.}
Table~\ref{tab:additional_ablations} reports four-seed results on CIFAR-10-S.
The complete model achieves $78.13\pm0.22\%$, outperforming CDLGN, CSDLR,
and CDLGN+CLEAR, consistent with the complementary effects on CIFAR-100.

\begin{table}[t]
\centering
\setlength{\tabcolsep}{2.5pt}
{\small
\begin{tabular}{@{}lrr@{}}
\toprule
\textbf{CIFAR-10-S variant} & \textbf{Acc. (\%)} & \textbf{$R_{\mathrm{id}}$ (\%)}\\
\midrule
CDLGN & $71.18\pm0.39$ & $72.80\pm0.27$\\
CSDLR & $74.03\pm0.44$ & $74.25\pm0.32$\\
CDLGN+CLEAR & $75.99\pm0.61$ & $32.55\pm0.73$\\
Stage I only & $76.36\pm0.71$ & $51.38\pm0.53$\\
Stage II only & $75.52\pm0.17$ & $44.51\pm0.12$\\
CSDLR+CLEAR & $\mathbf{78.13\pm0.22}$ & $34.61\pm0.25$\\
\bottomrule
\end{tabular}}
\caption{Component and stage ablations on CIFAR-10-S, 80K steps,
four seeds (mean$\pm$SD). Stage-only variants use CSDLR;
Stage II selects identity and the three highest-logit non-identity candidates
after 16-candidate training, without Stage-I discovery.}
\label{tab:additional_ablations}
\end{table}

Stage I alone, without reinitialization, achieves $76.36\pm0.71\%$ accuracy.
Stage II alone selects identity and the three highest-logit non-identity
candidates after 16-candidate training, then reinitializes and retrains them,
achieving $75.52\pm0.17\%$. Full CLEAR exceeds these
variants by $1.77$ and $2.61$ percentage points, respectively. Both candidate
discovery and subsequent retraining therefore contribute to the improvement.

\subsection{Analysis of Learned Boolean Architectures}
\label{sec:architecture_analysis}

\paragraph{Overall gate distribution.}
Figure~\ref{fig:motivation}(b) compares the hard-selected Boolean-function
distributions of CDLGN and CSDLR+CLEAR. In CDLGN, $82.67\%$ of the
discretized neurons select the residual-initialized identity function.
The identity ratio decreases to $28.49\%$ in CSDLR+CLEAR as more neurons select
other Boolean functions.

The ablation results indicate that this shift is mainly due to CLEAR.
CSDLR alone retains an identity ratio of $83.62\%$, whereas CDLGN+CLEAR
reduces it to $26.78\%$.

The most accurate variant, CSDLR+CLEAR, retains more identities than
CDLGN+CLEAR ($28.49\%$ versus $26.78\%$). A pass-through function can
provide a useful signal path in the learned circuit.

\begin{figure}[t]
    \centering
    \includegraphics[width=\columnwidth]
    {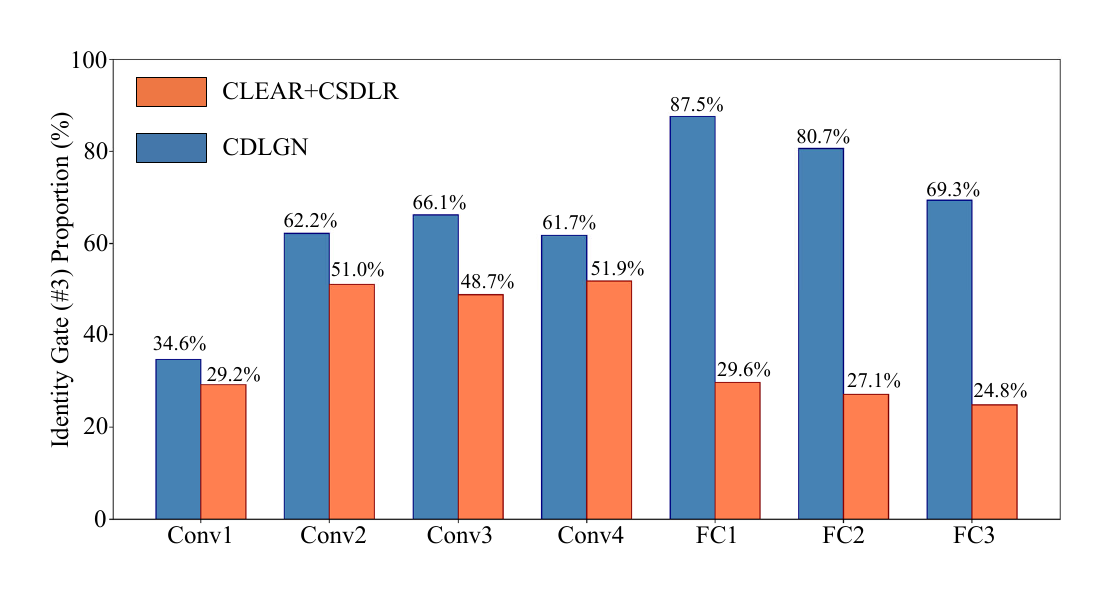}
    \caption{Layer-wise identity-gate ratios after hard discretization on
    CIFAR-100. CDLGN uses the original sequential routing and all 16 Boolean
    candidates, whereas CSDLR+CLEAR combines cross-stage dense routing with
    four-candidate discovery and retraining.}
    \label{fig:identity_layers}
\end{figure}

\paragraph{Layer-wise gate selection.}
Figure~\ref{fig:identity_layers} reports the identity-gate ratio in each
convolutional and fully connected logic layer. CDLGN has identity ratios of
$34.6\%$, $62.2\%$, $66.1\%$, and $61.7\%$ in Conv1--Conv4 and
$87.5\%$, $80.7\%$, and $69.3\%$ in FC1--FC3. CSDLR+CLEAR reduces these
ratios to $29.2\%$, $51.0\%$, $48.7\%$, and $51.9\%$ in Conv1--Conv4 and
$29.6\%$, $27.1\%$, and $24.8\%$ in FC1--FC3.

The identity ratios decrease by $5.4$, $11.2$, $17.4$, and $9.8$ percentage
points in Conv1--Conv4, respectively. Larger reductions appear in the fully
connected logic classifier, where FC1, FC2, and FC3 decrease by $57.9$,
$53.6$, and $44.5$ percentage points. The largest changes in gate selection therefore occur in the
logic classifier.
\subsection{FPGA Inference Latency}
\label{sec:fpga_latency}

Table~\ref{tab:fpga_latency} compares the CIFAR-10 accuracy and inference
latency of the proposed models with representative hardware-oriented networks.
Our results are obtained by simulating the hard-discretized Boolean circuits
in Vivado.
\begin{table}[t]
\centering
\setlength{\tabcolsep}{3pt}
{\small
\begin{tabular*}{\columnwidth}
{@{\extracolsep{\fill}}p{0.61\columnwidth}rr@{}}
\toprule
\textbf{Method} & \textbf{Latency} & \textbf{Acc. (\%)} \\
\midrule
FINN CNV~\cite{umuroglu2017finn}
    & 45.6\,$\mu$s & 80.10 \\
RebNet (1 res.)~\cite{ghasemzadeh2023rebnet}
    & 167\,$\mu$s & 80.59 \\
RebNet (2 res.)~\cite{ghasemzadeh2023rebnet}
    & 333\,$\mu$s & 85.94 \\
FracBNN~\cite{zhang2021fracbnn}
    & 356\,$\mu$s & 89.10 \\
TrueNorth (ASIC)~\cite{esser2016truenorth}
    & 801\,$\mu$s & 83.41 \\
FBNA CNV~\cite{fbna2018}
    & 1.92\,ms & 88.61 \\
Zhao FPGA-BNN~\cite{zhao2017bnnfpga}
    & 5.94\,ms & 88.54 \\
\midrule
LogicTreeNet-M~\cite{petersen2024convolutional}
    & 9\,ns & 71.01 \\
LogicTreeNet-B~\cite{petersen2024convolutional}
    & 24\,ns & 80.17 \\
\textbf{CSDLR+CLEAR-S (Ours)}
    & \textbf{9\,ns} & \textbf{78.13} \\
\textbf{CSDLR+CLEAR-L (Ours)}
    & \textbf{112\,ns} & \textbf{87.61} \\
\bottomrule
\end{tabular*}}
\caption{Hardware timing and CIFAR-10 accuracy. CSDLR+\allowbreak{}CLEAR-S and -L report
post-implementation Vivado circuit delays. Published results are reproduced
from \citet{petersen2024convolutional}. Devices and timing scopes differ.}
\label{tab:fpga_latency}
\end{table}

CSDLR+CLEAR-S achieves $78.13\%$ accuracy. Its Vivado circuit delay is
9\,ns, and its measured FPGA propagation delay is 9.6\,ns.
CSDLR+CLEAR-L obtains $87.61\%$ accuracy with a Vivado circuit delay of
112\,ns.

The measured and simulated delays characterize the deployed logic circuits;
hardware implementation and measurement details are provided in the
supplementary material.

\subsection{Deployment Properties}
\label{sec:deployment_properties}

CLEAR modifies training-time candidate optimization; after discretization,
each neuron executes one Boolean function without candidate probabilities or
elimination statistics. CSDLR changes inter-stage connectivity, while CLEAR
adds no inference-time operations to a fixed topology. The resulting models
therefore remain deterministic logic circuits. Further deployment details are
provided in the supplementary material.
\section{Discussion and Limitations}
\label{sec:discussion}
CLEAR focuses on improving Boolean-function competition within each logic
neuron, whereas CSDLR provides an initial exploration of connectivity design
for convolutional DLGNs. Because each logic neuron receives only two binary
inputs, the routing topology determines which spatial and channel information
can be propagated through the network. The effectiveness of CSDLR suggests
that connectivity optimization is a promising direction complementary to
Boolean-function selection. Future work may further investigate learnable
input selection, adaptive cross-layer routing, and joint optimization of
Boolean functions and network topology, while considering classification
accuracy, deployed gate count, routing cost, and critical-path latency.
\section{Conclusion}
\label{sec:conclusion}

We identified a strong residual-initialization bias in convolutional
DLGNs, with $82.67\%$ of the discretized neurons in the original CDLGN
selecting the initialized identity function, and introduced CSDLR and
CLEAR to address complementary limitations in information propagation
and candidate exploration. On CIFAR-100, their combination improves
accuracy from $39.53\%$ to $50.05\%$ at the same reported $11.84$M
deployed-gate count while reducing the identity-gate ratio to $28.49\%$.
On CIFAR-10, the small and large models achieve $78.13\%$ and $87.61\%$
accuracy with $3.14$M and $60.34$M gates, respectively, with the large
model outperforming LogicTreeNet-G by $1.32$ percentage points at a
comparable gate budget. Vivado reports inference latencies of 9\,ns and
112\,ns, and hard discretization preserves logic-only inference by
assigning one deterministic two-input Boolean function to every neuron.
\section*{Acknowledgments}
This work was supported by the National Key Research and Development Program of China under Grant 2025YFB2809401.

\renewcommand{\bibfont}{\fontsize{8.9}{9.8}\selectfont}
\setlength{\bibsep}{1.9pt plus 0.4pt minus 0.2pt}
\bibliography{aaai2027}

\input{supplementary.tex}
\end{document}

%% file: supplementary.tex
\twocolumn[{\centering\LARGE\bfseries Supplementary Material\par\medskip}]
\appendix
\setcounter{secnumdepth}{2}
\numberwithin{equation}{section}
\numberwithin{figure}{section}
\numberwithin{table}{section}

\section{Additional Experiments and Implementation Details}
\subsection{Training and Evaluation Settings}
CIFAR-10 and CIFAR-100 each contain 50,000 training and 10,000 test images
of size $32\times32$. The input representation uses fixed-threshold binary
features for regional edges, color, and neighboring brightness, with 32
thresholds in total; small-angle rotations are used for augmentation. The
CIFAR-10-S and CIFAR-10-L models follow the nominal convolutional scales of
LogicTreeNet-M and LogicTreeNet-G, respectively. For CIFAR-100, the controlled
variants use $k=1024$, identical convolutional widths and depths, and
five-times-wider fully connected logic layers. They share the optimizer,
augmentation, and total training budget.

All models trained in this work use AdamW with initial learning rate $0.02$, weight decay
$5\times10^{-4}$, batch size 128, and cosine learning-rate decay. The reported
budgets are 80K steps for CIFAR-10-S and 120K steps for CIFAR-10-L and the
CIFAR-100 variants. Experiments trained in this work use four random seeds,
with three runs per seed. For each seed, the run with the highest validation
accuracy is selected, and its test result is reported. The mean and standard
deviation are computed across the four selected seed-level test results. For the CIFAR-10-S component and stage ablations
and the sensitivity and candidate-size experiments, each run uses its
highest-validation-accuracy checkpoint for test evaluation. Published baseline
results retain their original values and are not claimed to have been retrained
under our settings.

The experiments were conducted on an x86\_64 server running CentOS Stream~9
with Linux kernel 5.14.0-687.el9.x86\_64. The server has two Intel Xeon
Gold~6230 CPUs at 2.10\,GHz (40 physical cores and 80 logical threads),
125\,GiB of memory, and 31\,GiB of swap space. It is equipped with six NVIDIA
GeForce RTX~4090 GPUs, each with 24,564\,MiB of memory. The NVIDIA driver
version is 580.126.16 and reports CUDA version 13.0. The software environment
uses Python~3.9.25, PyTorch~2.5.1+cu121 and torchvision~0.20.1+cu121; the
CUDA runtime used by PyTorch is 12.1. The development environment also uses
Visual Studio Code and a C++ compiler.

CLEAR uses $K=4$, $\kappa=\gamma=0.25$, fast/slow/variance EMA update rates
of $0.05/0.02/0.10$, margin $m=0.005$, patience $P=3$, check interval
$\Delta=200$, and warm-up $T_{\mathrm w}=3500$. Stage-II reinitialization uses
$\sigma=0.1$. Stage I starts with 16 candidates and protects the initialized
pass-through function, removing at most one other candidate per neuron at a
check. Stage II fixes the discovered four-candidate sets, resets their logits
and optimizer states, and retrains using the classification objective. The
Stage-I-only ablation retains the discovered logits without reinitialization;
the Stage-II-only ablation first trains all 16 candidates, selects identity
and the three highest-logit non-identity candidates, then reinitializes and
retrains without Stage-I discovery.

For a convolutional neuron, $\Omega_n$ indexes observations $o=(x,s)$
formed by samples and spatial positions; for a fully connected neuron, it
indexes samples. Let $H_x$ denote the feature tensor for sample $x$, and let
$\pi_{n,1}(s)$ and $\pi_{n,2}(s)$ be the two source indices determined by
neuron $n$'s fixed connectivity. Its inputs are
$a_{n,o}=H_x[\pi_{n,1}(s)]$ and $b_{n,o}=H_x[\pi_{n,2}(s)]$; all candidates
share this pair. Features are binary after hard discretization, while their
relaxed values are used in differentiable training. $\mathcal{L}_{\mathrm{task}}$
is the classification loss. The identity ratio $R_{\mathrm{id}}$
is the fraction of hard-discretized logic neurons selecting the designated
identity function. Identity functions can be implemented as wires after
discretization; a lower ratio is therefore a diagnostic of gate selection,
not an objective that is necessarily desirable on its own.

\subsection{Component and Stage Ablations on CIFAR-10}
Table~\ref{tab:app_stage_ablation} presents the four-seed CIFAR-10-S results
reported in the main paper. The CDLGN, CSDLR, CDLGN+CLEAR, and combined
variants compare the components; the stage-only rows use CSDLR. Full CLEAR exceeds Stage I only and Stage II only by
$1.77$ and $2.61$ percentage points in mean accuracy, respectively. These
comparisons support the contribution of both stages under the reported
settings; the reported standard deviations are not significance tests.

\begin{table}[t]
\centering\small
\setlength{\tabcolsep}{2.5pt}
\begin{tabular}{@{}lrr@{}}
\toprule
\textbf{CIFAR-10-S variant} & \textbf{Acc. (\%)} & \textbf{$R_{\mathrm{id}}$ (\%)}\\
\midrule
CDLGN & $71.18\pm0.39$ & $72.80\pm0.27$\\
CSDLR & $74.03\pm0.44$ & $74.25\pm0.32$\\
CDLGN+CLEAR & $75.99\pm0.61$ & $32.55\pm0.73$\\
Stage I only & $76.36\pm0.71$ & $51.38\pm0.53$\\
Stage II only & $75.52\pm0.17$ & $44.51\pm0.12$\\
CSDLR+CLEAR & $\mathbf{78.13\pm0.22}$ & $34.61\pm0.25$\\
\bottomrule
\end{tabular}
\caption{CIFAR-10-S component and stage ablations, 80K steps and four seeds
(mean$\pm$SD). The two stage-only variants use CSDLR; Stage II only uses
identity and the three highest-logit non-identity candidates after
16-candidate training, without Stage-I discovery.}
\label{tab:app_stage_ablation}
\end{table}

\subsection{Hyperparameter Sensitivity}
Table~\ref{tab:app_sensitivity} varies one parameter at a time, with all
others fixed. The default achieves $78.13\pm0.22\%$ accuracy; the tested
alternatives span $76.52\%$--$78.06\%$ mean accuracy.
The reinitialization scale $\sigma=0.1$ is fixed in these comparisons;
its sensitivity is not assessed in this table.
\begin{table*}[t]
\centering\small
\setlength{\tabcolsep}{6pt}
\begin{tabular}{@{}lrrrrr@{}}
\toprule
\textbf{Parameter} & \textbf{Default} & \textbf{Value 1} & \textbf{Acc. 1 (\%)} & \textbf{Value 2} & \textbf{Acc. 2 (\%)}\\
\midrule
Variance weight $\kappa$ & 0.25 & 0.15 & $76.87\pm0.73$ & 0.35 & $77.39\pm0.94$\\
Drift weight $\gamma$ & 0.25 & 0.15 & $77.50\pm0.43$ & 0.35 & $77.63\pm0.31$\\
Fast EMA update rate & 0.05 & 0.01 & $77.91\pm0.41$ & 0.10 & $77.23\pm0.63$\\
Slow EMA update rate & 0.02 & 0.01 & $77.48\pm0.40$ & 0.03 & $77.96\pm0.53$\\
Variance EMA update rate & 0.10 & 0.05 & $77.97\pm0.18$ & 0.15 & $78.01\pm0.29$\\
Margin $m$ & 0.005 & 0.004 & $77.49\pm0.58$ & 0.006 & $77.89\pm0.98$\\
Patience $P$ & 3 & 2 & $76.89\pm0.34$ & 4 & $77.81\pm0.65$\\
Check interval $\Delta$ & 200 & 150 & $77.54\pm0.87$ & 250 & $78.06\pm0.13$\\
Warm-up $T_{\mathrm w}$ & 3500 & 3000 & $76.52\pm1.46$ & 4000 & $77.92\pm0.35$\\
\bottomrule
\end{tabular}
\caption{One-factor sensitivity on CIFAR-10-S. Accuracy is
mean$\pm$SD over four seeds. Default accuracy is $78.13\pm0.22\%$, with $K=4$ and fixed $\sigma=0.1$.}
\label{tab:app_sensitivity}
\end{table*}

\subsection{Final Candidate-Set Size}
Table~\ref{tab:additional_candidate_size} compares $K=3,4,5,6$ on CIFAR-10-S.
$K=4$ achieves the highest mean accuracy among the tested choices.
Increasing $K$ further lowers the identity ratio but does not improve
accuracy, consistent with the main-paper observation that identity ratio
alone is not a performance objective. This comparison does not establish
that $K=4$ is optimal for every setting.
\begin{table}[t]
\centering\small
\setlength{\tabcolsep}{4pt}
\begin{tabular}{@{}rrr@{}}
\toprule
\textbf{$K$} & \textbf{Acc. (\%)} & \textbf{$R_{\mathrm{id}}$ (\%)}\\
\midrule
3 & $75.73\pm2.04$ & $42.63\pm0.35$\\
4 & $\mathbf{78.13\pm0.22}$ & $34.61\pm0.25$\\
5 & $77.58\pm0.51$ & $31.45\pm0.23$\\
6 & $76.45\pm0.57$ & $29.84\pm0.24$\\
\bottomrule
\end{tabular}
\caption{Candidate-size comparison on CIFAR-10-S, four seeds,
mean$\pm$SD. Each neuron retains one identity and $K-1$ non-identity candidates.}
\label{tab:additional_candidate_size}
\end{table}

\subsection{Additional Dataset and Hardware Results}
Table~\ref{tab:additional_results} reports the additional Tiny-ImageNet
comparison and the small-model on-board measurement, alongside the main
CIFAR-10 circuit results. On Tiny-ImageNet, we compare the baseline without
CSDLR or CLEAR against the complete method. The network is scaled for this
dataset by widening the fully connected layers and increasing the
convolutional depth. CSDLR+CLEAR improves accuracy from
$19.70\pm0.28\%$ to $28.58\pm0.47\%$, a gain of $8.88$ percentage points,
supporting the benefit of the method in this evaluated setting.

\begin{table}[t]
\centering\small
\setlength{\tabcolsep}{3pt}
\begin{tabular}{@{}lrr@{}}
\toprule
\textbf{Tiny-ImageNet} & \textbf{Acc. (\%)} & \textbf{Gain (pp)}\\
\midrule
Baseline & $19.70\pm0.28$ & ---\\
CSDLR+CLEAR & $28.58\pm0.47$ & 8.88\\
\midrule
\textbf{CIFAR-10 comparison} & \textbf{Acc. (\%)} & \textbf{Gates (M)}\\
\midrule
LogicTreeNet-M & 71.01 & 3.08\\
CSDLR+CLEAR-S & $78.13\pm0.22$ & 3.14\\
LogicTreeNet-G & 86.29 & 61.00\\
CSDLR+CLEAR-L & 87.61 & 60.34\\
\midrule
\textbf{Circuit latency} & \textbf{Vivado} & \textbf{AX7010}\\
\midrule
CSDLR+CLEAR-S & 9\,ns & 9.6\,ns\\
CSDLR+CLEAR-L & 112\,ns & ---\\
\bottomrule
\end{tabular}
\caption{Additional dataset results, gate counts, and circuit timings.
The small model has a 9.6ns physical measurement, distinct from its
9ns Vivado result; the large model has a 112ns Vivado simulation result.
The LogicTreeNet-M gate count is taken from the original paper.
Hardware comparisons are not platform matched.}

\label{tab:additional_results}
\end{table}

\section{Candidate-Utility Derivation}
\label{app:utility}

Consider a probabilistic logic neuron $n$ with active candidate set
$\mathcal{A}_n$. For observation $o\in\Omega_n$, define
\begin{align}
 p_{n,i}
 &=
 \frac{\exp(z_{n,i}/\tau)}
 {\sum_{j\in\mathcal{A}_n}\exp(z_{n,j}/\tau)},
 \label{eq:app_probability}\\
 y_{n,o}
 &=
 \sum_{j\in\mathcal{A}_n}
 p_{n,j}g_j(a_{n,o},b_{n,o}),
 \label{eq:app_output}
\end{align}
where $z_{n,i}$ is the candidate logit and $\tau>0$ is the Softmax
temperature. For compactness, let
$g_{n,i,o}=g_i(a_{n,o},b_{n,o})$ and
$q_{n,o}=\partial\mathcal{L}_{\mathrm{task}}/\partial y_{n,o}$.

\subsection{Derivative of the relaxed neuron output}

The Softmax Jacobian is
\begin{equation}
 \frac{\partial p_{n,j}}{\partial z_{n,i}}
 =
 \frac{1}{\tau}p_{n,j}
 \bigl(\mathbb{I}[i=j]-p_{n,i}\bigr).
 \label{eq:app_softmax_jacobian}
\end{equation}
Using Eq.~\eqref{eq:app_softmax_jacobian},
\begin{align}
 \frac{\partial y_{n,o}}{\partial z_{n,i}}
 &=
 \sum_{j\in\mathcal{A}_n}
 g_{n,j,o}
 \frac{\partial p_{n,j}}{\partial z_{n,i}} \\
 &=
 \frac{1}{\tau}
 \left(
 p_{n,i}g_{n,i,o}
 -p_{n,i}\sum_{j\in\mathcal{A}_n}p_{n,j}g_{n,j,o}
 \right) \\
 &=
 \frac{1}{\tau}p_{n,i}
 \bigl(g_{n,i,o}-y_{n,o}\bigr).
 \label{eq:app_output_derivative}
\end{align}
The architecture-logit gradient therefore satisfies
\begin{align}
 \frac{\partial\mathcal{L}_{\mathrm{task}}}{\partial z_{n,i}}
 &=
 \sum_{o\in\Omega_n}
 q_{n,o}
 \frac{\partial y_{n,o}}{\partial z_{n,i}} \\
 &=
 \frac{p_{n,i}}{\tau}
 \sum_{o\in\Omega_n}
 q_{n,o}\bigl(g_{n,i,o}-y_{n,o}\bigr).
 \label{eq:app_gradient_intermediate}
\end{align}
With the candidate utility
\begin{equation}
 r_{n,i}
 =
 -\frac{1}{|\Omega_n|}
 \sum_{o\in\Omega_n}
 q_{n,o}\bigl(g_{n,i,o}-y_{n,o}\bigr),
 \label{eq:app_utility}
\end{equation}
Eq.~\eqref{eq:app_gradient_intermediate} becomes
\begin{equation}
 \boxed{
 \frac{\partial\mathcal{L}_{\mathrm{task}}}{\partial z_{n,i}}
 =
 -\frac{|\Omega_n|}{\tau}p_{n,i}r_{n,i}}
 \label{eq:app_gradient_relation}
\end{equation}
which is the gradient relation used in the main paper.
The ordinary logit gradient contains an explicit factor $p_{n,i}$,
which can suppress its magnitude when the candidate probability is
small. The utility $r_{n,i}$ does not contain this explicit
multiplicative factor, although it can still depend indirectly on
the candidate probabilities through the mixed output $y_{n,o}$
and the loss gradient $q_{n,o}$.

\subsection{First-order interpretation}

Let $\mathbf{y}_n=(y_{n,o})_{o\in\Omega_n}$ and let
$\mathbf{g}_{n,i}=(g_{n,i,o})_{o\in\Omega_n}$ denote the output obtained by
replacing the relaxed mixture of neuron $n$ with candidate $g_i$, while all
other variables are held fixed. A first-order expansion gives
\begin{align}
 &\mathcal{L}_{\mathrm{task}}(\mathbf{g}_{n,i})
 -\mathcal{L}_{\mathrm{task}}(\mathbf{y}_n)\notag\\
 &\quad=
 \sum_{o\in\Omega_n}
 q_{n,o}\bigl(g_{n,i,o}-y_{n,o}\bigr)
 +\mathcal{R}_{n,i} \\
 &\quad=
 -|\Omega_n|r_{n,i}+\mathcal{R}_{n,i},
 \label{eq:app_taylor_utility}
\end{align}
where $\mathcal{R}_{n,i}$ is the higher-order remainder. Thus, when the
first-order approximation is locally accurate, a larger positive
$r_{n,i}$ predicts a larger decrease in task loss after replacing the
mixture with $g_i$. If the higher-order remainder is substantial, the
utility alone does not guarantee a decrease in the actual task loss.
CLEAR uses this quantity for candidate comparison rather than dividing the
observed logit gradient by a potentially very small probability.

\section{Residual Initialization Bias}
\label{app:initialization}

Let the residual-initialized identity candidate have initial logit $c$, while
the remaining 15 candidates have logit zero. Its initial probability is
\begin{equation}
 p_{\mathrm{id}}^{(0)}
 =
 \frac{\exp(c/\tau)}{\exp(c/\tau)+15}.
 \label{eq:app_identity_probability}
\end{equation}
For any non-identity candidate $g_j$,
\begin{equation}
 p_j^{(0)}
 =
 \frac{1}{\exp(c/\tau)+15},
 \qquad
 \frac{p_{\mathrm{id}}^{(0)}}{p_j^{(0)}}
 =
 \exp(c/\tau).
 \label{eq:app_identity_odds}
\end{equation}
With $c=5$ and $\tau=1$,
$p_{\mathrm{id}}^{(0)}\approx0.9082$, whereas each non-identity candidate
has probability approximately $0.0061$. The identity-to-non-identity odds are
$\exp(5)\approx148.41$. Combining this result with
Eq.~\eqref{eq:app_gradient_relation} explains why residual initialization
creates strongly asymmetric early competition: before task-dependent logits
have adapted, each non-identity candidate receives a much smaller
probability-scaled architecture gradient.

\section{Confidence-Guided Elimination}
\label{app:elimination}

For an active non-identity candidate $g_i$, let $\theta_{n,i}$ denote its
latent expected normalized utility over the current stage of training. CLEAR
constructs the interval
\begin{equation}
 [L_{n,i},U_{n,i}]
 =
 [\mu_{n,i}^{f}-B_{n,i},\mu_{n,i}^{f}+B_{n,i}],
 \label{eq:app_interval}
\end{equation}
where
\begin{equation}
 B_{n,i}
 =
 \kappa\sqrt{v_{n,i}+\epsilon}
 +
 \gamma\left|\mu_{n,i}^{f}-\mu_{n,i}^{s}\right|.
 \label{eq:app_radius}
\end{equation}
The first term accounts for minibatch variability, while the fast--slow
difference enlarges the interval when the utility estimate is drifting.

Let $b_n$ be the third-ranked non-identity candidate according to the lower
bounds $L_{n,i}$. This candidate forms the retention boundary because Stage I
keeps three non-identity candidates together with the protected identity
candidate.

\begin{proposition}[Conditional safety of one elimination check]
\label{prop:conditional_safety}
Assume that all active non-identity candidates are simultaneously covered by
their intervals,
\begin{equation}
 \theta_{n,i}\in[L_{n,i},U_{n,i}]
 \quad\text{for every active }i.
 \label{eq:app_coverage_event}
\end{equation}
If a lower-ranked candidate $g_j$ satisfies
\begin{equation}
 U_{n,j}<L_{n,b_n}-m,
 \qquad m\geq0,
 \label{eq:app_elimination_condition}
\end{equation}
then
\begin{equation}
 \theta_{n,j}<\theta_{n,b_n}-m.
 \label{eq:app_true_gap}
\end{equation}
Consequently, $g_j$ cannot belong to the three highest-utility non-identity
candidates under the covered utilities.
\end{proposition}

\begin{proof}
Under Eq.~\eqref{eq:app_coverage_event},
$\theta_{n,j}\leq U_{n,j}$ and
$\theta_{n,b_n}\geq L_{n,b_n}$. Therefore,
\begin{equation}
 \theta_{n,j}
 \leq U_{n,j}
 <L_{n,b_n}-m
 \leq\theta_{n,b_n}-m.
\end{equation}
Since $b_n$ is already the third candidate according to the conservative
retention ranking, every candidate below it that satisfies
Eq.~\eqref{eq:app_elimination_condition} lies below the retention boundary
under the covered utilities.
\end{proof}

Proposition~\ref{prop:conditional_safety} is conditional: it states what the
elimination rule implies when the intervals cover the latent utilities. It
does not claim an unconditional finite-sample guarantee for the EMA-based
intervals. The margin $m$ and the consecutive-failure counter reduce the
sensitivity of the practical rule to isolated noisy checkpoints. Specifically,
the counter
\begin{equation}
 c_{n,j}^{(t)}
 =
 \begin{cases}
 c_{n,j}^{(t-1)}+1,
 & U_{n,j}^{(t)}<L_{n,b_n}^{(t)}-m,\\
 0, & \text{otherwise}
 \end{cases}
 \label{eq:app_counter}
\end{equation}
requires the same ordering evidence to persist for $P$ consecutive checks
before $g_j$ becomes removable.

\section{One-by-One Candidate Elimination}
\label{app:one_by_one}

Suppose candidate $g_j$ is removed from a neuron and the remaining logits are
unchanged. For every survivor $i\neq j$, Softmax renormalization gives
\begin{equation}
 p'_{n,i}
 =
 \frac{\exp(z_{n,i}/\tau)}
 {\sum_{k\neq j}\exp(z_{n,k}/\tau)}
 =
 \frac{p_{n,i}}{1-p_{n,j}}.
 \label{eq:app_renormalization}
\end{equation}
The new relaxed output is therefore
\begin{align}
 y'_{n,o}
 &=
 \sum_{i\neq j}
 \frac{p_{n,i}}{1-p_{n,j}}g_{n,i,o} \\
 &=
 \frac{y_{n,o}-p_{n,j}g_{n,j,o}}
 {1-p_{n,j}},
 \label{eq:app_output_after_removal}
\end{align}
and the exact output change is
\begin{equation}
 y'_{n,o}-y_{n,o}
 =
 \frac{p_{n,j}}{1-p_{n,j}}
 \bigl(y_{n,o}-g_{n,j,o}\bigr).
 \label{eq:app_removal_change}
\end{equation}
Hence, every permanent removal changes the mixture probabilities, the neuron
output, and subsequently the utilities of all remaining candidates. In confidence-guided checks, removing
at most one candidate at each checkpoint allows the network and its running
statistics to adapt before the next decision. In contrast, a batch removal
would make later decisions in the same checkpoint depend on statistics
computed for a candidate set that no longer exists.

Because each neuron begins with 16 candidates and Stage I terminates with four,
exactly 12 candidates are removed per neuron. The confidence-guided path is:
\begin{equation}
 16\rightarrow15\rightarrow\cdots\rightarrow4.
 \label{eq:app_elimination_path}
\end{equation}
The protected identity candidate is excluded from these removal decisions;
the final set therefore contains the identity candidate and three selected
non-identity candidates.

\section{Four-Candidate Reinitialization}
\label{app:reinitialization}

Let $\mathcal{A}_n^{\star}$ be the four-candidate set discovered in Stage I.
Stage II draws
\begin{equation}
 z_{n,i}\overset{\mathrm{i.i.d.}}{\sim}\mathcal{N}(0,\sigma^2),
 \qquad i\in\mathcal{A}_n^{\star}.
 \label{eq:app_reinitialization}
\end{equation}

\begin{proposition}[Exchangeability after reinitialization]
\label{prop:exchangeability}
Before Stage-II optimization, the four surviving candidates are exchangeable.
For every $i\in\mathcal{A}_n^{\star}$,
\begin{equation}
 \mathbb{E}[p_{n,i}]=\frac14,
 \qquad
 \Pr\!\left(i=\argmax_{j\in\mathcal{A}_n^{\star}}z_{n,j}\right)=\frac14.
 \label{eq:app_reinit_symmetry}
\end{equation}
\end{proposition}

\begin{proof}
The joint distribution of the four i.i.d. logits is invariant to every
permutation of candidate indices. The Softmax mapping is permutation
equivariant, so all four probabilities have the same expectation. Since they
sum to one, each expectation equals $1/4$. The Gaussian distribution is
continuous, so ties occur with probability zero; permutation symmetry then
assigns probability $1/4$ to each candidate being the unique maximum.
\end{proof}

The proposition does not state that the four candidates remain equally likely
after training. It states that Stage II removes deterministic numerical
advantages inherited from the residual initialization, unequal survival times,
and repeated renormalization in Stage I. Subsequent asymmetry is created by
task-driven optimization within the discovered candidate set.

\section{CSDLR Path Analysis}
\label{app:csdlr}

Represent the feed-forward logic network by a directed acyclic graph
$G=(V,E)$, where vertices denote logic blocks and directed edges denote feature
routes. Let $v_{\mathrm{out}}$ be the classifier vertex and let
$d_G(v,v_{\mathrm{out}})$ be the length of the shortest directed path from
vertex $v$ to the classifier. Let $G_{\mathrm{seq}}=(V,E_{\mathrm{seq}})$
be the sequential network and let
\begin{equation}
 G_{\mathrm{dense}}
 =
 (V,E_{\mathrm{seq}}\cup E_{\mathrm{cs}})
 \label{eq:app_dense_graph}
\end{equation}
be the CSDLR network, where $E_{\mathrm{cs}}$ contains the added cross-stage
routes.

\begin{proposition}[Non-increasing shortest path]
For any vertex $v$ that reaches the classifier in the sequential network,
\begin{equation}
 d_{G_{\mathrm{dense}}}(v,v_{\mathrm{out}})
 \leq
 d_{G_{\mathrm{seq}}}(v,v_{\mathrm{out}}).
 \label{eq:app_path_bound}
\end{equation}
\end{proposition}

\begin{proof}
Every directed path in $G_{\mathrm{seq}}$ remains present in
$G_{\mathrm{dense}}$ because
$E_{\mathrm{seq}}\subseteq E_{\mathrm{seq}}\cup E_{\mathrm{cs}}$.
The minimum over the enlarged set of paths therefore cannot exceed the
minimum over the original set.
\end{proof}

For a shallow representation $\mathbf{h}_l$, backpropagation can be written as
a sum over directed computational paths from block $l$ to the loss:
\begin{equation}
 \frac{\partial\mathcal{L}}{\partial\mathbf{h}_l}
 =
 \sum_{\pi\in\Pi(l\rightarrow\mathcal{L})}
 \left(
 \prod_{e\in\pi}J_e
 \right)
 \frac{\partial\mathcal{L}}
 {\partial\mathbf{h}_{\mathrm{end}(\pi)}},
 \label{eq:app_path_gradient}
\end{equation}
where $J_e$ is the Jacobian associated with edge $e$. CSDLR enlarges the path
set and can introduce paths with fewer successive logic transformations. This
is the precise structural claim used in the paper. Equation
\eqref{eq:app_path_bound} does not imply that the gradient norm must increase
for every input, because path contributions may have different magnitudes and
signs.

\section{Complexity and Deployment}
\label{app:complexity}

For a network with $N$ probabilistic logic neurons, Stage I begins with
$16N$ active candidate logits. After candidate discovery, Stage II optimizes
$4N$ logits, reducing the active candidate-optimization space by
\begin{equation}
 1-\frac{4N}{16N}=75\%.
 \label{eq:app_parameter_reduction}
\end{equation}
This reduction concerns trainable candidate logits and their associated
statistics, not the deployed Boolean-gate count. After hard discretization,
each neuron retains only
\begin{equation}
 \widehat{i}_n
 =
 \argmax_{i\in\mathcal{A}_n^{\star}}z_{n,i},
 \qquad
 \widehat{y}_{n,o}
 =
 g_{\widehat{i}_n}(a_{n,o},b_{n,o}).
 \label{eq:app_hard_gate}
\end{equation}
Candidate probabilities, running utilities, confidence intervals, and failure
counters are discarded. CLEAR therefore changes training-time optimization
but adds no probabilistic or floating-point operation to the exported circuit.
CSDLR changes the Boolean routing topology; provided that its alignment
operators are implemented by indexing, wiring, copying, or logic pooling, the
resulting discretized network remains a deterministic Boolean circuit.

\clearpage
\section{FPGA Implementation and On-Board Validation}
\label{app:fpga}

\begin{figure}[!h]
    \centering
    \includegraphics[width=0.95\columnwidth]{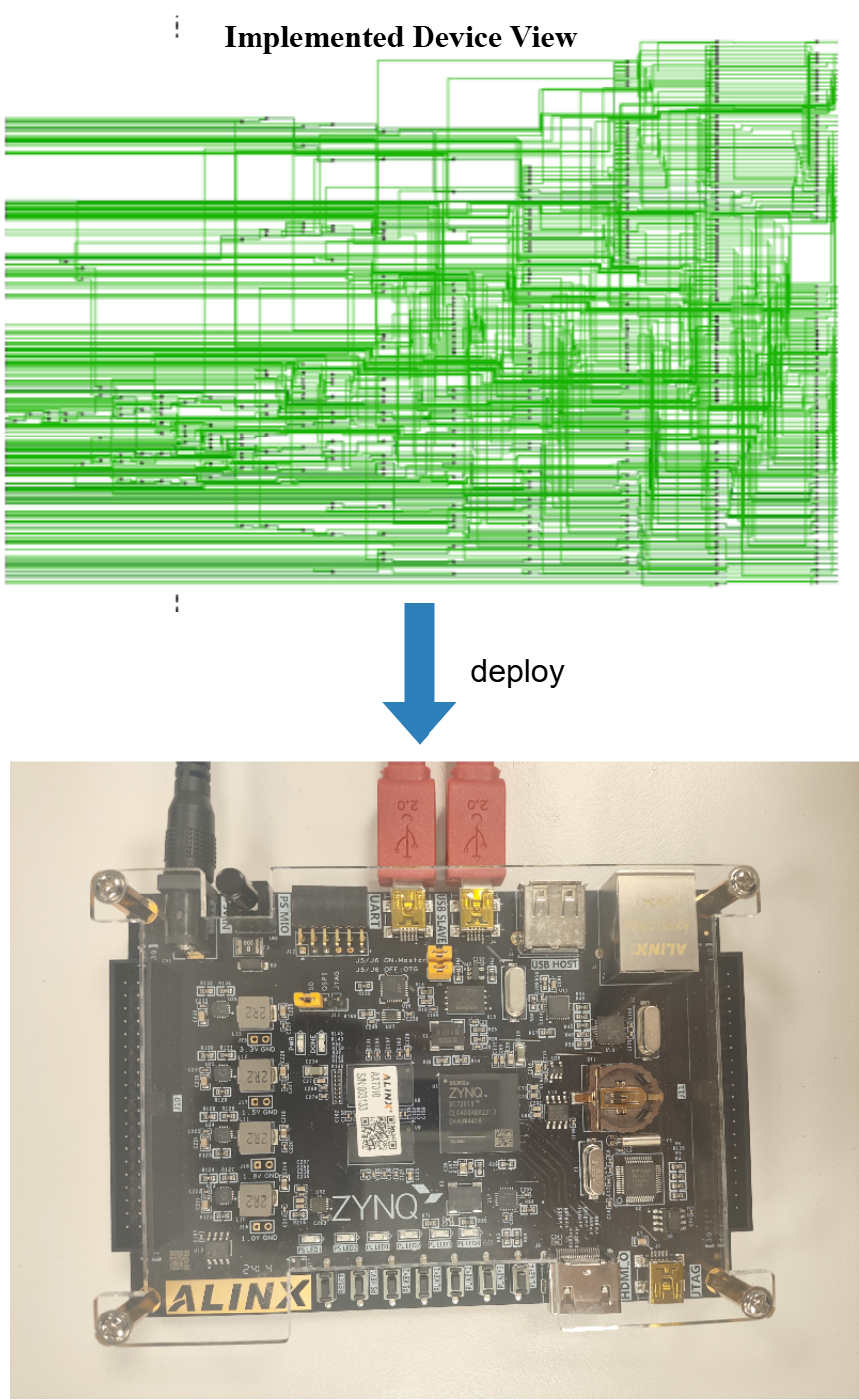}
    \caption{FPGA implementation and physical deployment of
    CSDLR+CLEAR-S. The upper panel shows the Vivado implemented-device
    view after placement and routing, while the lower panel shows the
    ALINX AX7010 board used for on-board validation. Each probabilistic
    logic neuron is hard-discretized into one deterministic two-input
    Boolean function before hardware generation.}
    \label{fig:app_fpga_deployment}
\end{figure}

\newpage
\subsection{Hardware setup and deployment flow}

CSDLR+CLEAR-S is deployed on an ALINX AX7010 board equipped with a Xilinx
Zynq-7000 XC7Z010-1CLG400C device. After Stage-II retraining, the
highest-logit Boolean candidate is selected for every logic neuron. The
resulting truth tables and fixed routing topology are exported as
synthesizable RTL, so the inference core contains only Boolean operations and
wiring. Training-only quantities, including candidate probabilities, utility
statistics, confidence intervals, and elimination counters, are not included
in the deployed circuit.

The RTL is synthesized, optimized, placed, and routed in Vivado, after which
the generated bitstream is programmed into the programmable logic of the
AX7010. Figure~\ref{fig:app_fpga_deployment} shows the placed-and-routed small
model and its physical deployment. The same RTL-generation and implementation
flow is used for CSDLR+CLEAR-L; owing to its larger circuit scale, the large
model is evaluated through Vivado implementation and timing analysis rather
than on-board deployment.

\subsection{Functional and latency evaluation}

Before timing evaluation, the generated RTL is checked against the
hard-discretized software model using the same binary test inputs, and the
class-output bits are compared for functional consistency. Because the
inference core is combinational, latency is defined as the end-to-end
input-to-output propagation delay of one forward pass. Software preprocessing,
host-to-board transfer, and result readout are excluded from this circuit-level
latency.

For CSDLR+CLEAR-S, the post-implementation timing result is further validated
on the AX7010 board. The measured propagation delay is $9.6\,\mathrm{ns}$,
compared with the Vivado result of $9\,\mathrm{ns}$. This board-level agreement
supports the implementation-based evaluation of the larger circuit, for which
Vivado reports $112\,\mathrm{ns}$. These values correspond to the complete
hard-discretized inference path rather than the delay of an individual logic
layer.